\ifdefined\XeTeXversion\else\pdfoutput=1\fi
\documentclass[journal]{IEEEtran}
\IEEEoverridecommandlockouts

\usepackage{amsmath,amssymb,amsthm}
\usepackage{booktabs}
\usepackage{graphicx}
\usepackage{xcolor}
\usepackage{cite}
\usepackage[hidelinks]{hyperref}

\DeclareMathSizes{10}{10}{7}{6}
\DeclareMathSizes{9}{9}{7}{6}
\DeclareMathSizes{8}{8}{6}{6}
\DeclareMathSizes{7}{7}{6}{6}
\DeclareMathSizes{6}{6}{6}{6}
\DeclareMathSizes{5}{6}{6}{6}

\newtheorem{theorem}{Theorem}
\newtheorem{lemma}{Lemma}
\newtheorem{proposition}{Proposition}

\newcommand{\RThmOneInflFour}{17.8\ensuremath{\times}}
\newcommand{\RThmOneInflSixteen}{43.9\ensuremath{\times}}

\newcommand{\RThmOneMissThirtyTwo}{77.8\%}
\newcommand{\RThmOneMaxMcDiff}{0.11}
\newcommand{\RThmTwoMaxJacErr}{6.05 \times 10^{-8}}
\newcommand{\RThmThreeCovFive}{95.05\%}
\newcommand{\RThmThreeCovTen}{90.34\%}
\newcommand{\RUniDetPruned}{94.0\%}

\newcommand{\RUniConfEvals}{11.7}
\newcommand{\RUniNoDecompEvals}{135.6}

\newcommand{\RUniDxSafeEvals}{182.6}

\newcommand{\RUniTopkMaxReg}{20.31}
\newcommand{\RArmDetPruned}{44.0\%}

\newcommand{\RArmDxSafeEvals}{107.7}

\newcommand{\RPendDetPruned}{29.1\%}

\newcommand{\RPendConfEvals}{51.2}
\newcommand{\RPendNoDecompEvals}{115.7}

\newcommand{\RPendDxSafeEvals}{240.5}

\newcommand{\RPendTopkMaxReg}{58.87}
\newcommand{\RQuadConfPruned}{96.4\%}
\newcommand{\RQuadConfEvals}{17.0}
\newcommand{\RQuadConfCov}{98.8\%}
\newcommand{\RQuadEpMaxPruned}{95.6\%}
\newcommand{\RQuadNoDecompEvals}{195.3}

\newcommand{\RQuadDxSafeEvals}{233.3}
\newcommand{\RQuadDxGain}{13.7\ensuremath{\times}}
\newcommand{\RQuadGradSafeEvals}{228.6}

\newcommand{\RQuadDirGainConf}{14.8\ensuremath{\times}}
\newcommand{\RQuadTopkMaxReg}{17.17}

\newcommand{\RQuadEagerEight}{1.34\ensuremath{\times}}
\newcommand{\RQuadEagerSixteen}{1.67\ensuremath{\times}}
\newcommand{\RQuadLazyOne}{1.01\ensuremath{\times}}
\newcommand{\RQuadLazySixteen}{1.42\ensuremath{\times}}
\newcommand{\RQuadEagerOne}{0.56\ensuremath{\times}}
\newcommand{\RQuadRmseOne}{0.0160}
\newcommand{\RQuadRmseTwelve}{0.090}
\newcommand{\RClQuadConfSpd}{1.16\ensuremath{\times}}
\newcommand{\RClQuadConfBv}{1.32\%}
\newcommand{\RLatConfPruned}{94.9\%}
\newcommand{\RLatConfEvals}{20.8}
\newcommand{\RLatConfCov}{98.1\%}
\newcommand{\RLatEpMaxPruned}{93.7\%}

\newcommand{\RLatDecompGain}{1.38\ensuremath{\times}}
\newcommand{\RLatDoSafeEvals}{175.9}
\newcommand{\RLatDzSafeEvals}{207.9}

\newcommand{\RLatDirGainConf}{6.4\ensuremath{\times}}
\newcommand{\RLatZmCov}{0.4\%}
\newcommand{\RLatZmUpdMiss}{4.17\%}

\newcommand{\RLatZmMaxReg}{2.64}
\newcommand{\RLatRankMiss}{0.21\%}

\newcommand{\RLatCostRTwoOne}{0.933}
\newcommand{\RLatCostRTwoTwo}{0.968}
\newcommand{\RLatClrMaeOne}{0.062}
\newcommand{\RLatClrMaeTwo}{0.041}
\newcommand{\RLatEncUs}{58}
\newcommand{\RLatEagerEight}{1.36\ensuremath{\times}}
\newcommand{\RLatEagerSixteen}{1.87\ensuremath{\times}}
\newcommand{\RLatLazyOne}{0.99\ensuremath{\times}}
\newcommand{\RLatLazySixteen}{1.34\ensuremath{\times}}
\newcommand{\RLatEagerOne}{0.41\ensuremath{\times}}

\newcommand{\RLOneDetSixteen}{1.57\ensuremath{\times}}

\newcommand{\RLTwoEagerEight}{1.94\ensuremath{\times}}
\newcommand{\RLTwoEagerSixteen}{2.51\ensuremath{\times}}
\newcommand{\RLTwoLazyOne}{1.01\ensuremath{\times}}
\newcommand{\RLTwoEagerOne}{0.73\ensuremath{\times}}
\newcommand{\RLTwoLazySixteen}{2.09\ensuremath{\times}}

\newcommand{\RDepthOneDetPruned}{97.0\%}
\newcommand{\RDepthThreeDetPruned}{36.4\%}
\newcommand{\RDepthThreeConfPruned}{97.2\%}
\newcommand{\RClUniConfSpd}{1.63\ensuremath{\times}}
\newcommand{\RClUniConfBv}{1.88\%}
\newcommand{\RClUniOodBv}{16.33\%}

\newcommand{\RClPendConfSpd}{1.29\ensuremath{\times}}
\newcommand{\RClPendConfBv}{0.00\%}
\newcommand{\RClPendDxFastMax}{38.22}
\newcommand{\RClPendTopkMax}{52.09}
\newcommand{\RVerRealTotal}{400}
\newcommand{\RVerForgTotal}{45}
\newcommand{\RVerLines}{735}
\newcommand{\RUniDirGainConf}{8.7\ensuremath{\times}}
\newcommand{\RArmDirGainConf}{5.6\ensuremath{\times}}
\newcommand{\RPendDirGainConf}{1.9\ensuremath{\times}}
\newcommand{\RRankPendMiss}{0.21\%}

\newcommand{\RDetSlackUni}{$-7.21 \times 10^{-2}$}
\newcommand{\RDetSlackArm}{$-1.93 \times 10^{-1}$}
\newcommand{\RDetSlackPend}{$-5.86 \times 10^{-4}$}

\newcommand{\RBoundUsMin}{64}
\newcommand{\RBoundUsMax}{743}
\newcommand{\RReZFullContact}{57.5\%}
\newcommand{\RReZFullDepth}{2.08}
\newcommand{\RReZFullCost}{39.99}
\newcommand{\RReZFullResp}{4.83}
\newcommand{\RReZFullRespP}{5.27}
\newcommand{\RReZCCTwoResp}{1.53}
\newcommand{\RReZCCTwoRespP}{3.48}
\newcommand{\RReZCCFiveResp}{1.92}
\newcommand{\RReZCCFiveRespP}{4.59}

\newcommand{\RReZCCTenRespP}{7.79}
\newcommand{\RReZFlTwoTime}{0.14}
\newcommand{\RReZCCTwoTime}{0.62}
\newcommand{\RReZCCFiveDelta}{0.67}
\newcommand{\RReZCCFiveWins}{34/40}
\newcommand{\RReZCCFiveP}{6.9\times 10^{-6}}

\newcommand{\RReEFullContact}{10.0\%}

\newcommand{\RReEFullCost}{40.55}

\newcommand{\RReECCFiveResp}{1.87}
\newcommand{\RReECCFiveRespP}{4.21}

\newcommand{\RReECCFiveDelta}{0.56}
\newcommand{\RReECCFiveWins}{32/40}
\newcommand{\RReECCFiveP}{9.6\times 10^{-6}}
\newcommand{\RReECCFiveContact}{5.0\%}

\newcommand{\RReEBvMax}{2.25\%}

\title{Certified Directional Re-Screening for Real-Time Planning With Learned World Models}

\author{Gen~Zhang and Yingying~Wang%
\thanks{G.~Zhang (ORCID: 0009-0000-3576-4842) and Y.~Wang (ORCID: 0009-0004-1877-7528) are with Beijing Wisdom Scholar International Education Consulting Co., Ltd.\ (Wisdom Scholar AI), Beijing, China (e-mail: gen.zhang@berkeley.edu; ying.w05@icloud.com).}%
\thanks{Corresponding author: Gen~Zhang.}}

\begin{document}
\maketitle

\begin{abstract}
Sampling-based model predictive control with a learned world model scores a library of candidate action sequences, keeps a few survivors, and may receive several state updates before the next cycle. Re-scoring only the survivors can miss a better pruned candidate; re-scoring the whole library repeats most of the work. We ask when a pruned candidate can be discarded without changing the decision. We first show that norm-based triggers are ill-suited to this task: near a safety boundary, an isotropic trigger that never misses a switch fires with probability tending to one as the dimension grows, even when scaled by the gradient norm. We then propose certified directional re-screening. Each trajectory cost is split into a smooth part and monotone, possibly discontinuous, barrier terms, and trajectory sensitivities computed once per cycle give lower bounds after the update. A deterministic certificate based on layerwise curvature bounds of tanh networks returns the full re-scoring decision; a split-conformal variant does so with probability at least $1-\alpha$ and remains effective for the deeper and higher-dimensional models we test, including a latent world model with learned cost and clearance heads. On five benchmarks with state or latent dimension up to 16, the conformal certificate re-evaluates 1.5--17.4\% of the pruned candidates without missing a switch and needs 1.9--14.8 times fewer rollouts than its isotropic counterpart. End-to-end CPU latency falls by up to 2.5 times; in closed loop on the unicycle, decisions match full re-planning and, after a per-cycle preparation, each update is answered about three times faster.
\end{abstract}


\section{Introduction}
\label{sec:intro}

\IEEEPARstart{S}{ampling-based} planners such as MPPI~\cite{williams2017mppi}, PETS~\cite{chua2018pets}, PlaNet~\cite{hafner2019planet}, and TD-MPC~\cite{hansen2022tdmpc,hansen2024tdmpc2} evaluate a library $\mathcal{A}$ of $A$ candidate action sequences of horizon $H$ through a learned world model $f_\theta$ and execute the best one~\cite{rawlings2017mpc,lin2024rlmpc,manzoor2025compound}. On embedded controllers this evaluation competes with perception and estimation for a small CPU budget, while state estimates keep arriving from filters, visual-inertial odometry, or delayed sensors, and the executive may request an action at any time. The planner must therefore hold a valid decision after every update. A common compromise is to roll out the full library once at the estimate $\hat{x}_0$, keep a survivor set $\mathcal{S}$ of $K \ll A$ candidates, and re-score only the survivors when the refinements $\hat{x}_1,\dots,\hat{x}_M$ arrive.

This compromise is least reliable near obstacles and state constraints~\cite{ames2019cbf}, where a small shift of the estimate can push every survivor into a barrier, or move a pruned detour clear of one. In our benchmarks, re-scoring only the survivors produces decision regret of up to \RUniTopkMaxReg{} on a unicycle corridor (where a typical episode cost is about 40), \RPendTopkMaxReg{} on a constrained Gymnasium pendulum, and \RQuadTopkMaxReg{} on a 12-D quadrotor. Re-scoring the full library on every update avoids this but scales with $MA$.

\begin{figure*}[!t]
  \centering
  \includegraphics[width=\textwidth]{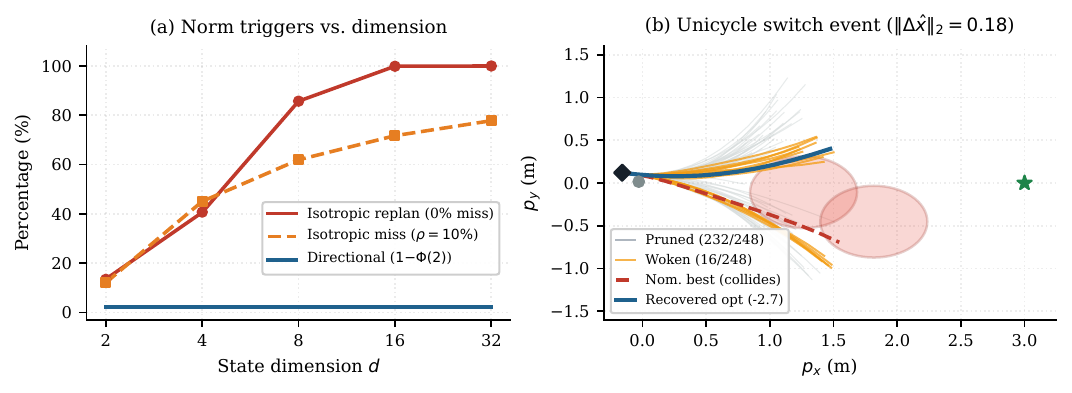}
  \caption{(a)~Replan rate of exact directional screening and of the best isotropic norm trigger with zero missed switches, and miss rate of an isotropic trigger with a $10\%$ replan budget, versus dimension $d$ (lines: Theorem~\ref{thm:1}; markers: Monte Carlo with $5\times10^5$ and $2\times10^5$ samples, $\delta{=}2\sigma$). (b)~An illustrative held-out unicycle update ($\|\Delta\hat{x}\|_2{=}0.18$) after which the best survivor is blocked: the deterministic bounds discard $232$ of the $248$ pruned candidates, re-evaluate $16$, and recover the collision-free minimizer.}
  \label{fig:blindness}
\end{figure*}

The usual middle ground is an event trigger~\cite{heemels2012event}: re-score everything when $\|\hat{x}_m-\hat{x}_0\|_2$ exceeds a threshold. We show that such triggers are poorly suited to this problem. Whether a pruned candidate overtakes the survivors depends on the component of the innovation along a few task-relevant directions, while the norm is dominated by the remaining $d-1$ components. A trigger that never misses a switch therefore fires almost always in moderate dimension, and one with a fixed firing budget misses most switches (Fig.~\ref{fig:blindness}a). Survivor-cost triggers have a different blind spot: they do not fire when a pruned detour improves while the survivors stay unchanged.

We instead bound the cost of every pruned candidate at the new state. Splitting each trajectory cost into a smooth part and monotone barrier terms, we combine linear trajectory sensitivities $\Phi_{a,h,0}\Delta_m$, computed once per cycle, with deterministic or conformal remainder terms. A pruned candidate whose lower bound is at least the best survivor cost cannot be the minimizer and is discarded; only the remaining candidates are rolled out (Fig.~\ref{fig:blindness}b). The idea parallels safe screening rules for sparse regression~\cite{elghaoui2012safe,fercoq2015mind}, which discard variables with a certificate instead of a heuristic. Our contributions are as follows.
\begin{enumerate}
  \item \emph{Limits of norm-based triggers} (Theorem~\ref{thm:1}). For Gaussian innovations we give exact replan and miss probabilities of isotropic triggers near a safety boundary, a threshold penalty of order $\kappa^{-1/2}$ under anisotropic curvature, and show that the dimension effect remains when the trigger is scaled per candidate by its gradient norm.
  \item \emph{Decomposed directional certificates} (Lemma~\ref{lem:lip}, Theorem~\ref{thm:2}, Proposition~\ref{prop:latent}, Theorem~\ref{thm:3}). A deterministic certificate (\texttt{Cert-Det}) propagates second-order remainders along each trajectory with a discrete Duhamel recursion, avoiding the $L_f^H$ growth of scalar Lipschitz chaining, and handles arbitrary non-increasing barrier penalties. It extends to latent world models through curvature bounds for learned tanh cost and clearance heads. A split-conformal variant (\texttt{Cert-Conf}) calibrates the remainders jointly over the library and guarantees the full re-scoring decision with probability at least $1-\alpha$.
  \item \emph{Deployment} (Section~\ref{sec:online}). Batched backward-mode Jacobians make preparation cheap; a ski-rental rule~\cite{karlin1994ski} removes the overhead when few updates arrive; and certificates can be checked by a stand-alone NumPy program.
  \item \emph{Evaluation} (Section~\ref{sec:eval}). Five benchmarks with $d \in \{2,4,12\}$ and a $32$-D observation, $16$-D latent model; matched comparisons that isolate directionality and decomposition; end-to-end timing; closed-loop control on three systems; and a closed-loop study of response latency, safety margins, and library size.
\end{enumerate}

\emph{Scope.} We target CPU-bound controllers in which rollouts of the library dominate the planning budget and a decision is needed after every update. Savings counted in rollouts are hardware-independent, but how they translate into latency depends on the hardware; we report single-thread CPU timings only and leave GPU and multi-threaded implementations to future work. If the time of the next actuation were known in advance, re-scoring the library once just before it would suffice; the certificates are useful when it is not. The guarantees concern fidelity to full re-planning with the given world model and library, not physical safety, which depends on model accuracy and the cost design.

\section{Related Work}
\label{sec:related}

\textbf{Sampling-based MPC and world models.} MPPI~\cite{williams2017mppi}, PETS~\cite{chua2018pets}, PlaNet~\cite{hafner2019planet}, TD-MPC~\cite{hansen2022tdmpc,hansen2024tdmpc2}, and DreamerV3~\cite{hafner2025dreamerv3} plan through learned dynamics; recent TNNLS work combines learning and MPC for constrained systems~\cite{lin2024rlmpc,manzoor2025compound}. Anytime and metareasoning methods~\cite{horvitz1988reasoning,russell1991principles,zilberstein1996anytime} and knowledge-gradient policies~\cite{frazier2009correlated} decide how to spend evaluations under uncertainty. Funnel libraries~\cite{majumdar2017funnel} and reachability-based trajectory design~\cite{kousik2020bridging} precompute the robustness of trajectory families to state perturbations offline; we instead certify, online and per update, which members of an already evaluated library may have become optimal.

\textbf{Sensitivity-based MPC.} Real-time iteration~\cite{diehl2005rti}, advanced-step NMPC~\cite{zavala2009advanced}, and sIPOPT~\cite{pirnay2012sipopt} use parametric sensitivities of a single locally optimal solution to react quickly to new state estimates. We use sensitivities of many fixed candidates and bound the linearization error, so that the discrete choice among them is preserved even with non-smooth barriers.

\textbf{Event-triggered control.} Event- and self-triggered schemes recompute inputs when a state or error norm crosses a threshold~\cite{heemels2012event,tabuada2007event}, and event-triggered MPC re-solves the optimal control problem on such events~\cite{li2014eventmpc}. Theorem~\ref{thm:1} explains why norm thresholds are costly for library re-screening and Table~\ref{tab:direction} quantifies the gap.

\textbf{Neural network verification and conformal control.} Interval and linear relaxation methods~\cite{gowal2018ibp,weng2018fastlin,zhang2018crown}, Lipschitz estimation~\cite{fazlyab2019lipsdp}, curvature bounds for smooth-activation networks~\cite{singla2020second}, closed-loop reachability~\cite{hu2020reachsdp}, and abstraction~\cite{boudardara2024innabstract} certify network outputs over input sets. Repeating such analyses for $A$ trajectories at every update would cost more than the rollouts they replace; we instead precompute one linearization per trajectory and pay a matrix--vector product per update. Learning-based safe MPC bounds model error for physical safety~\cite{koller2018learning}, and conformal prediction~\cite{vovk2005conformal,lei2018conformal,angelopoulos2023conformal} has been used for collision avoidance with predicted agents~\cite{lindemann2023conformal_mpc,dixit2023adaptive}. Lemma~\ref{lem:lip} is a layerwise variant of such curvature bounds; our contribution is their propagation along trajectories and the decomposition that admits discontinuous barriers. \texttt{Cert-Conf} calibrates linearization residuals jointly over the library to certify the action choice.

\textbf{Screening and certifying algorithms.} Safe screening rules eliminate variables of sparse models before optimization using dual certificates~\cite{elghaoui2012safe,fercoq2015mind}, and lazy search evaluates expensive edges only when they can affect the result~\cite{dellin2016lazysp}; our certificates play the same role for candidate trajectories. Certifying algorithms output a checkable witness with each answer~\cite{mcconnell2011certifying}, which motivates our stand-alone checker. The preparation decision is a ski-rental problem~\cite{karlin1994ski,borodin1998online}; we use the classical analysis.

\section{Problem Formulation and Limits of Norm Triggers}
\label{sec:setup}

Let $f_\theta : \mathbb{R}^{d_x} \times \mathbb{R}^{d_u} \to \mathbb{R}^{d_x}$ be a trained world model, optionally conditioned on an episode context. For a library $\mathcal{A} = \{u^{(1)}, \dots, u^{(A)}\}$ of horizon $H$, candidate $a$ generates $x_{a,0}(x) = x$ and $x_{a,h+1}(x) = f_\theta(x_{a,h}(x), u_h^{(a)})$. We consider costs
\begin{equation}
  Q_a(x) = Q_a^{\mathrm{sm}}(x) + Q_a^{\mathrm{bar}}(x),
  \label{eq:decomp}
\end{equation}
where $Q_a^{\mathrm{sm}}(x) = \sum_{h=0}^{H-1} c_h(x_{a,h}(x), u_h^{(a)}) + c_H(x_{a,H}(x))$ has twice continuously differentiable stage costs with $\nabla_{xx}^2 c_h \succeq -\mu_h I$ for some $\mu_h \ge 0$ ($\mu_h = 0$ for convex costs), and
\begin{equation}
  Q_a^{\mathrm{bar}}(x) = \sum_{h=0}^{H} \sum_{k=1}^{K_{\mathrm{bar}}} \phi_k\bigl(d_k(x_{a,h}(x))\bigr)
  \label{eq:barrier}
\end{equation}
collects non-negative, non-increasing, possibly discontinuous penalties $\phi_k$ of signed clearances $d_k$, such as obstacle distances $\|p(x) - c_k\|_2 - r_k$, box constraints, or a learned clearance predictor.

In each cycle, Stage~1 evaluates all candidates at $\hat{x}_0$ and keeps the $K$ best as survivors $\mathcal{S}$. Then $M \ge 1$ updates $\hat{x}_1,\dots,\hat{x}_M$ arrive with innovations $\Delta_m = \hat{x}_m - \hat{x}_0$. At update $m$ the reference decision is $a_m^* \in \arg\min_{a \in \mathcal{A}} Q_a(\hat{x}_m)$, the regret of returning $\hat{a}_m$ is $Q_{\hat{a}_m}(\hat{x}_m) - Q_{a_m^*}(\hat{x}_m)$, and a \emph{switch} occurs when $\min_{s\in\mathcal{S}} Q_s(\hat{x}_m) > Q_{a_m^*}(\hat{x}_m)$. Since an action may be requested after any update, the goal is to return $a_m^*$ after every update at low cost.

An isotropic trigger $G_\tau(\Delta) = \mathbf{1}[\|\Delta\|_2 > \tau]$ re-scores the whole library when it fires and only $\mathcal{S}$ otherwise. Theorem~\ref{thm:1} describes its cost in stylized but representative situations.

\begin{theorem}[Limits of isotropic triggers]
\label{thm:1}
Let $\Delta \sim \mathcal{N}(0, \sigma^2 I_d)$ with $d \ge 2$.
\begin{enumerate}
  \item[(a)] \emph{Barrier.} Let the smooth costs be constant, let survivor $s^*$ (and every other survivor) incur a penalty $P > \gamma > 0$ whenever $v^\top \Delta > \delta$ for a unit normal $v$ and margin $\delta > 0$, and let a pruned barrier-free candidate have cost $Q_{s^*}(\hat{x}_0) + \gamma$. Then:
  \begin{enumerate}
    \item[(i)] screening on $v^\top \Delta > \delta$ replans with probability $p_{\mathrm{dir}} = 1 - \Phi(\delta/\sigma)$ and has zero regret;
    \item[(ii)] an isotropic trigger with zero missed switches needs $\tau \le \delta$ and hence replans with probability
    \begin{equation}
      p_{\mathrm{iso}} \ge 1 - F_{\chi_d^2}\bigl((\delta/\sigma)^2\bigr),
      \label{eq:thm1_iso}
    \end{equation}
    which tends to $1$ as $d \to \infty$, so that $p_{\mathrm{iso}}/p_{\mathrm{dir}} \to (1 - \Phi(\delta/\sigma))^{-1}$ for every such trigger;
    \item[(iii)] with replan rate $\rho \in (0,1)$, i.e., $\tau_\rho = \sigma\sqrt{F_{\chi_d^2}^{-1}(1-\rho)}$, the conditional miss rate is
    \begin{align}
      &\Pr\bigl[\|\Delta\|_2 \le \tau_\rho \mid v^\top \Delta > \delta\bigr] \nonumber\\
      &= \frac{1}{p_{\mathrm{dir}}} \int_{\delta/\sigma}^{\max(\delta/\sigma,\, \tau_\rho/\sigma)} \varphi(z) \nonumber\\
      &\qquad\times F_{\chi_{d-1}^2}\bigl((\tau_\rho/\sigma)^2 - z^2\bigr)\,dz,
      \label{eq:thm1_miss}
    \end{align}
    which tends to $1 - \rho$ as $d \to \infty$.
  \end{enumerate}
  \item[(b)] \emph{Anisotropic curvature.} Let a pruned candidate have cost $Q_a(x) = \frac{1}{2} x^\top \mathrm{diag}(\lambda_1,\dots,\lambda_d) x$ with $\lambda_1 \ge \dots \ge \lambda_d > 0$ and $\kappa = \lambda_1/\lambda_d$, let the survivor cost be $c - \gamma$ with $0 < \gamma < c$, and let nominal states range over $\mathcal{E}_c = \{x : Q_a(x) = c\}$. A state-independent isotropic trigger without misses on $\mathcal{E}_c$ needs $\tau \le t^* < 2\gamma/\sqrt{2c\lambda_1}$, whereas at $x_0 = \sqrt{2c/\lambda_d}\, e_d$ the first-order directional bound fires only if $-\Delta_d > \tau_{\mathrm{dir}} := \gamma/\sqrt{2c\lambda_d}$. Moreover $\kappa^{-1/2} < t^*/\tau_{\mathrm{dir}} < 2\kappa^{-1/2}$.
  \item[(c)] \emph{Gradient-scaled triggers.} Let a pruned candidate admit the bound $\underline{Q}_a^{\mathrm{dir}}(\Delta) = Q_a(\hat{x}_0) + g_a^\top \Delta - \varrho(\|\Delta\|_2)$ with non-decreasing $\varrho \ge 0$, and let $\underline{Q}_a^{\mathrm{iso}}(\Delta) = Q_a(\hat{x}_0) - \|g_a\|_2 \|\Delta\|_2 - \varrho(\|\Delta\|_2)$ use the same information. Then $\underline{Q}_a^{\mathrm{iso}} \le \underline{Q}_a^{\mathrm{dir}}$, and for gap $\gamma = Q_a(\hat{x}_0) - U > 0$ and $\varrho \equiv 0$ the two bounds fire with probabilities
  \begin{equation}
    p_{\mathrm{dir}}^{\mathrm{cert}} = 1{-}\Phi\Bigl(\frac{\gamma}{\sigma \|g_a\|_2}\Bigr),\quad
    p_{\mathrm{iso}}^{\mathrm{cert}} = 1{-}F_{\chi_d^2}\Bigl(\frac{\gamma^2}{\sigma^2 \|g_a\|_2^2}\Bigr).
    \label{eq:thm1c}
  \end{equation}
\end{enumerate}
\end{theorem}

The proof is given in the supplementary material, together with those of Theorems~\ref{thm:3} and~\ref{thm:4}. Part~(a) compares norm triggers with screening that knows the barrier normal, and Part~(b) compares a state-independent threshold with a state-dependent bound; Part~(c) shows that the dimension effect persists even when both use the same state-dependent information. The proofs are elementary, but the effects are large. For $\delta = 2\sigma$ ($p_{\mathrm{dir}} = 2.28\%$), a zero-miss isotropic trigger fires on $40.6\%$ of updates at $d = 4$ (\RThmOneInflFour{} more often) and on $99.9\%$ at $d = 16$ (\RThmOneInflSixteen{}); with a $10\%$ budget it misses \RThmOneMissThirtyTwo{} of switches at $d = 32$. Whitening with the sensor covariance (Mahalanobis triggers) does not help, because the covariance carries no information about obstacle normals or candidate sensitivities. Part~(c) separates two effects: scaling by the gradient norm removes the $\kappa$-dependence of Part~(b) but not the dimension dependence, because the norm still aggregates all directions. Section~\ref{sec:exp_dir} examines this for $d$ from $2$ to $16$.

\section{Certified Decomposed Directional Lower Bounds}
\label{sec:certs}

At update $m$ our procedure evaluates the survivors exactly, giving $U_m = \min_{s\in\mathcal{S}} Q_s(\hat{x}_m)$, computes a lower bound $\underline{Q}_a(\hat{x}_m) \le Q_a(\hat{x}_m)$ for every $a \notin \mathcal{S}$, and rolls out only $\mathcal{V}_m = \{a \notin \mathcal{S} : \underline{Q}_a(\hat{x}_m) < U_m\}$. Evaluating $U_m$ exactly means that a survivor entering a barrier raises the threshold, so that more pruned candidates are re-evaluated (we call them \emph{woken}); bounding the barrier term through an \emph{upper} bound on each clearance means that a pruned candidate leaving an obstacle is never discarded by mistake.

\subsection{Deterministic Certificate}

We consider residual tanh world models with $L$ hidden layers,
\begin{align}
  z_0 &= [x; u; c], \quad
  z_\ell = \tanh(W_\ell z_{\ell-1} + b_\ell)\ \ (\ell=1,\dots,L), \nonumber\\
  f_\theta&(x, u; c) = x + \eta (W_{\mathrm{out}} z_L + b_{\mathrm{out}}),
  \label{eq:wm}
\end{align}
with residual scale $\eta > 0$, and write $C_2 := \sup_{t} |\tanh''(t)| = 4/(3\sqrt{3}) \approx 0.770$.

\begin{lemma}[Layerwise Lipschitz and curvature bounds]
\label{lem:lip}
Fix $u$ and $c$, let $\widetilde{W}_1$ be the columns of $W_1$ acting on $x$ and $\widetilde{W}_k = W_k$ for $k \ge 2$. Set $\ell_0 = 1$, $h_0 = 0$, and for $k=1,\dots,L$
\begin{align}
  \ell_k &= \|\widetilde{W}_k\|_2\,\ell_{k-1}, \nonumber\\
  h_k &= C_2 \|\widetilde{W}_k\|_{2\to\infty}\|\widetilde{W}_k\|_2 \ell_{k-1}^2 + \|\widetilde{W}_k\|_2 h_{k-1},
  \label{eq:lem_rec}
\end{align}
where $\|\widetilde{W}_k\|_{2\to\infty}$ is the largest row norm. With $L_f = 1 + \eta \|W_{\mathrm{out}}\|_2 \ell_L$ and $H_f = \eta \|W_{\mathrm{out}}\|_2 h_L$, for all $x, x'$
\begin{align}
  &\|f_\theta(x', u) - f_\theta(x, u)\|_2 \le L_f \|x' - x\|_2, \label{eq:lem_b1}\\
  &\bigl\|f_\theta(x', u) - f_\theta(x, u) - D_x f_\theta(x, u)(x' - x)\bigr\|_2 \nonumber\\
  &\qquad \le \tfrac{1}{2} H_f \|x' - x\|_2^2. \label{eq:lem_b2}
\end{align}
\end{lemma}

Chaining $L_f$ over the horizon gives a factor $L_f^H$ that grows quickly even when the actual Jacobian products remain bounded; a certificate based on it prunes $9.6\%$ of the candidates on the unicycle and none on the other benchmarks. We therefore propagate remainders along each trajectory. Let $F_{a,h} = D_x f_\theta(x_{a,h}(\hat{x}_0), u_h^{(a)})$, $\Phi_{a,h,k} = F_{a,h-1}\cdots F_{a,k}$ with $\Phi_{a,h,h}=I$, and precompute the inexpensive upper bounds
\begin{equation}
  \begin{aligned}
  S_{a,h,k} &:= \min\Bigl(\|\Phi_{a,h,k+1}\|_F,\; \sqrt{\|\Phi_{a,h,k+1}\|_1 \|\Phi_{a,h,k+1}\|_\infty}\Bigr)\\
  &\ \ge \|\Phi_{a,h,k+1}\|_2,
  \end{aligned}
  \label{eq:schur}
\end{equation}

\begin{theorem}[Deterministic certificate]
\label{thm:2}
For a candidate $a$ and $\Delta_m \in \mathbb{R}^{d_x}$ let $\hat{e}_{a,h} = \Phi_{a,h,0}\Delta_m$, $E_{a,0} = \|\Delta_m\|_2$, $R_{a,0} = 0$, and for $h=1,\dots,H$
\begin{equation}
  R_{a,h} = \sum_{k=0}^{h-1} S_{a,h,k}\,\tfrac{1}{2} H_f E_{a,k}^2,
  \qquad
  E_{a,h} = \|\hat{e}_{a,h}\|_2 + R_{a,h}.
  \label{eq:duhamel_rec}
\end{equation}
Let $e_{a,h} = x_{a,h}(\hat{x}_m) - x_{a,h}(\hat{x}_0)$. Then:
\begin{enumerate}
  \item[(1)] $\|e_{a,h} - \hat{e}_{a,h}\|_2 \le R_{a,h}$ and $\|e_{a,h}\|_2 \le E_{a,h}$ for $0 \le h \le H$.
  \item[(2)] With $g_{a,h} = \nabla_x c_h(x_{a,h}(\hat{x}_0))$ and $g_a = \sum_{h=0}^H \Phi_{a,h,0}^\top g_{a,h}$,
  \begin{align}
    Q_a^{\mathrm{sm}}(\hat{x}_m) \ge{}& Q_a^{\mathrm{sm}}(\hat{x}_0) + g_a^\top \Delta_m \nonumber\\
    &- \sum_{h=0}^{H} \bigl(\|g_{a,h}\|_2 R_{a,h} + \tfrac{1}{2}\mu_h E_{a,h}^2\bigr).
    \label{eq:lb_smooth}
  \end{align}
  \item[(3)] For every non-increasing $\phi_k$: (i)~if $d_k(x) = \|p_k(x) - c_k\|_2 - r_k$ with $p_k$ having Lipschitz constant $L_k$ and curvature constant $H_{p_k}$, then $\phi_k(d_k(x_{a,h}(\hat{x}_m)))$ is at least
  \begin{equation}
    \phi_k\Bigl(\bigl\|p_k(x_{a,h}(\hat{x}_0)) + Dp_k\,\hat{e}_{a,h} - c_k\bigr\|_2 + \bar{r}_{a,h,k} - r_k\Bigr)
    \label{eq:lb_barrier}
  \end{equation}
  with $\bar{r}_{a,h,k} = L_k R_{a,h} + \frac{1}{2} H_{p_k} E_{a,h}^2$; (ii)~if $d_k$ is $C^2$ with $\|\nabla^2 d_k\|_2 \le H_{d,k}$, then $\phi_k(d_k(x_{a,h}(\hat{x}_m)))$ is at least
  \begin{equation}
    \phi_k\Bigl(d_k + \nabla d_k^\top \hat{e}_{a,h} + \|\nabla d_k\|_2 R_{a,h} + \tfrac{1}{2} H_{d,k} E_{a,h}^2\Bigr),
    \label{eq:lb_barrier_c2}
  \end{equation}
  where $d_k$ and $\nabla d_k$ are evaluated at $x_{a,h}(\hat{x}_0)$.
  \item[(4)] Let $\underline{Q}_a^{\mathrm{det}}(\hat{x}_m)$ be the sum of \eqref{eq:lb_smooth} and the barrier bounds (in floating point we set it to $-\infty$ when a remainder overflows). Evaluating $\mathcal{S} \cup \{a \notin \mathcal{S} : \underline{Q}_a^{\mathrm{det}}(\hat{x}_m) < U_m\}$ returns a minimizer of $Q_a(\hat{x}_m)$ over $\mathcal{A}$ for every $\Delta_m$.
\end{enumerate}
\end{theorem}

The bound is \emph{directional}: the first-order terms $g_a^\top\Delta_m$ and $Dp_k\hat{e}_{a,h}$ use the innovation itself, and only the remainders depend on $\|\Delta_m\|_2$. Because the remainders grow with $\|\Delta_m\|_2^2$ and $\|\Delta_m\|_2 = \Theta(\sqrt{d})$ for isotropic noise, \texttt{Cert-Det} becomes loose for deep or high-dimensional models; Section~\ref{sec:exp_highdim} shows where this happens. All guarantees are stated in exact arithmetic; the checker of Section~\ref{sec:online} recomputes the bounds in float64 and accepts with tolerance $10^{-4}$.

\subsection{Latent World Models}
\label{sec:latent_ext}

Latent planners~\cite{hafner2019planet,hansen2022tdmpc,hansen2024tdmpc2} encode an observation $o \in \mathbb{R}^{d_o}$ as $z = E_\psi(o) \in \mathbb{R}^{d_z}$, roll out latent dynamics $z_{h+1} = f_\theta(z_h, u_h)$, and predict a stage cost $c_\phi(z)$ and clearances $d_{\omega,k}(z)$ with learned heads. When an observation $o_m$ arrives, one encoder pass (\RLatEncUs{}~$\mu$s in our setting) gives the exact latent innovation $\Delta_{z,m} = E_\psi(o_m) - E_\psi(o_0)$. Since the goal is fidelity to full latent re-planning from $E_\psi(o_m)$, no Lipschitz bound on the encoder is needed. The remaining ingredient is a curvature bound for the heads.

\begin{proposition}[Curvature of tanh heads]
\label{prop:latent}
Let $h(z) = w^\top \tanh(W z + b) + b_0$ with $W \in \mathbb{R}^{m \times d_z}$, $w \in \mathbb{R}^m$, and $M_h := \operatorname{diag}(|w|^{1/2}) W$. Then $\|\nabla_z^2 h(z)\|_2 \le C_2 \|M_h\|_2^2$ for all $z$, and the bound is attained for suitable weights.
\end{proposition}

Consequently $\nabla_z^2 c_\phi \succeq -\mu_{\mathrm{cost}} I$ and $\|\nabla_z^2 d_{\omega,k}\|_2 \le H_{d,k}$ with explicit constants, and Theorem~\ref{thm:2}(2) and \eqref{eq:lb_barrier_c2} apply in latent space. Because it weights each hidden unit by $|w_j|$ inside the spectral norm, the bound is never larger than $C_2\|w\|_\infty\|W\|_2^2$ or $C_2\|w\|_1\max_j\|W_{j,:}\|_2^2$.

\subsection{Split-Conformal Certificate}

When depth, stiffness, or dimension loosen the worst-case remainders, we keep the directional first-order terms and replace the remainders by split-conformal quantiles~\cite{vovk2005conformal,lei2018conformal,angelopoulos2023conformal} calibrated jointly over the library on $N_{\mathrm{cal}}$ independent episodes. For calibration episode $i$ with innovation $\Delta^{(i)}$ and a small constant $\varepsilon_0 > 0$, define the normalized worst-case residuals
\begin{align}
  r_{\mathrm{sm}}^{(i)} &= \frac{\max_{a\in\mathcal{A}} \bigl[Q_a^{\mathrm{sm}}(\hat{x}_0^{(i)}) + g_a^\top \Delta^{(i)} - Q_a^{\mathrm{sm}}(\hat{x}_1^{(i)})\bigr]_+}{\|\Delta^{(i)}\|_2^2 + \varepsilon_0}, \label{eq:conf_sm}\\
  r_{\mathrm{pos}}^{(i)} &= \frac{\max_{a,h} \|e_{a,h}^{(i)} - \hat{e}_{a,h}^{(i)}\|_2 / \omega_h}{\|\Delta^{(i)}\|_2^2 + \varepsilon_0}, \label{eq:conf_pos}
\end{align}
with $[u]_+ = \max(0,u)$ and horizon weights $\omega_h = \max(0.1, h/H)$. For non-linear barrier maps or learned clearance heads, the numerator of $r_{\mathrm{pos}}^{(i)}$ is the corresponding one-sided clearance residual $\max_{a,h,k}[d_k(x_{a,h}(\hat{x}_1)) - d_k(x_{a,h}(\hat{x}_0)) - \nabla d_k^\top \hat{e}_{a,h}]_+/\omega_h$. Let $k_\alpha = \lceil (N_{\mathrm{cal}}+1)(1-\alpha/2) \rceil$ and let $\hat{q}_{\mathrm{sm}}, \hat{q}_{\mathrm{pos}}$ be the $k_\alpha$-th order statistics if $k_\alpha \le N_{\mathrm{cal}}$ and $+\infty$ otherwise. Replacing the smooth remainder in \eqref{eq:lb_smooth} by $\hat{q}_{\mathrm{sm}}(\|\Delta_m\|_2^2 + \varepsilon_0)$ and the clearance remainder by $\hat{q}_{\mathrm{pos}}(\|\Delta_m\|_2^2 + \varepsilon_0)\omega_h$ gives $\underline{Q}_a^{\mathrm{conf}}(\hat{x}_m)$.

\begin{theorem}[Coverage of \texttt{Cert-Conf}]
\label{thm:3}
If the test pair (episode, innovation) is exchangeable with the $N_{\mathrm{cal}}$ calibration pairs, one per calibration episode, then for every $\alpha \in (0,1)$
\begin{equation}
  \Pr\Bigl[\forall a \in \mathcal{A}:\ \underline{Q}_a^{\mathrm{conf}}(\hat{x}_1) \le Q_a(\hat{x}_1)\Bigr] \ge 1 - \alpha,
  \label{eq:thm3}
\end{equation}
and hence the re-screened decision is a minimizer with probability at least $1-\alpha$. Calibrating instead with the episode maxima $\max_{m \le M} r^{(i,m)}$ gives simultaneous coverage of all $M$ updates of a test episode.
\end{theorem}

In the open-loop benchmarks the $M$ innovations of an episode are i.i.d.\ perturbations of $\hat{x}_0$, so each test update is marginally exchangeable with the calibration draws. In closed loop, where states depend on earlier decisions, we calibrate on one uniformly sampled (cycle, update) pair per calibration episode rolled out with Full Replan. Since \texttt{Cert-Conf} reproduces these decisions except on an event of probability at most $\alpha$ per update, the test distribution differs from the calibration distribution only on that event.

\section{Preparation, Scheduling, and Checking}
\label{sec:online}

\textbf{Preparation.} The certificates need the step Jacobians $F_{a,h}$ for the pruned candidates. For residual networks with $d_x$ much smaller than the hidden width, we compute them in backward mode over the $d_x$ output rows with one batched matrix product per layer, which agrees with PyTorch automatic differentiation to within $\RThmTwoMaxJacErr{}$. \texttt{Cert-Conf} needs only $\Phi_{a,h,0}$ and not the table $S_{a,h,k}$, and we pre-contract the pullbacks $g_a$ and the barrier rows so that each update costs one matrix--vector product per bound.

\textbf{When to prepare.} Preparation is a one-time cost $C_{\mathrm{prep}}$ that pays off only if enough updates arrive, and $M$ is usually unknown. This is a ski-rental problem~\cite{karlin1994ski,borodin1998online}; we use the standard rules and claim no novelty for them.

\begin{theorem}[Lazy preparation]
\label{thm:4}
Let $c_{\mathrm{ex},m} \ge 0$ be the extra cost of handling update $m$ without preparation and $W_m = \sum_{j \le m} c_{\mathrm{ex},j}$. The offline optimum is $\min(W_M, C_{\mathrm{prep}})$. Preparing once $W_m \ge C_{\mathrm{prep}}$ is $2$-competitive and never prepares, thus paying $W_M = \mathrm{OPT}$, when $W_M < C_{\mathrm{prep}}$; preparing once $W_m \ge C_{\mathrm{prep}}\ln(1 + (e{-}1)U)$ with $U \sim \mathrm{Unif}(0,1)$ is $e/(e{-}1)$-competitive in expectation. With discrete updates both ratios increase by at most $c_{\max}/C_{\mathrm{prep}}$.
\end{theorem}

\textbf{Checking.} A silent error in a constant or a numerical overflow could make the planner discard the true minimizer. The planner therefore emits a JSON certificate that a stand-alone checker (\RVerLines{} lines of NumPy, no PyTorch) verifies in six stages: schema and partition checks, hashes binding weights, problem data and calibration, independent recomputation of $L_f$, $H_f$ and the head constants, re-evaluation of the survivors and woken candidates, recomputation of every pruned lower bound, and consistency of the guarantee type. The specification and the adversarial test catalogue are given in the supplementary material.

\section{Experiments}
\label{sec:eval}

All experiments run on one Apple M5 Max machine (128~GB RAM, PyTorch~2.15~\cite{paszke2019pytorch}, Gymnasium~1.4~\cite{towers2024gymnasium}) with a single CPU thread. Training, calibration, and test seeds are disjoint (supplementary material). Unless stated otherwise, $A = 256$, $K = 8$, $H = 12$, $\alpha = 0.05$, $N_{\mathrm{cal}} = 60$ (so that $k_\alpha = N_{\mathrm{cal}}$), and each benchmark has 60 test episodes with 8 updates each. Statistical comparisons use two-sided Wilcoxon signed-rank tests over the 60 episodes; when one method uses fewer rollouts in every episode the test gives $p = 1.6 \times 10^{-11}$, which we report as $p < 10^{-10}$.

\textbf{Checks of the theory.} The formulas of Theorem~\ref{thm:1} agree with Monte Carlo estimates to within \RThmOneMaxMcDiff{} percentage points for $d \in \{2,4,8,16,32\}$. Lemma~\ref{lem:lip} has no violations in $150{,}000$ random tests, \eqref{eq:schur} none in $50{,}000$, and the bounds of Theorem~\ref{thm:2} none in $3{,}000$. Over $500$ random calibration--test splits, the two-score procedure of Theorem~\ref{thm:3} attains a mean joint coverage of $96.74\%$ for $\alpha = 0.05$ and $90.45\%$ for $\alpha = 0.10$ (single-score split conformal: \RThmThreeCovFive{} and \RThmThreeCovTen{}). For Proposition~\ref{prop:latent}, $586$ exact Hessians computed by automatic differentiation never exceed the bound, and rank-one weights attain it.

\subsection{State-Space Benchmarks}
\label{sec:exp_multienv}

We use three benchmarks with learned residual tanh models with one hidden layer of width 128: (A)~a unicycle in a corridor with two obstacles that change per episode ($d_x = 4$); (B)~a two-link arm with a non-convex end-effector cost and forbidden regions ($d_x = 4$, $\mu_h > 0$), where only $1.4\%$ of switches involve a barrier and the smooth part dominates; and (C)~a pendulum trained on $12{,}000$ transitions of Gymnasium \texttt{Pendulum-v1} with velocity and forbidden-sector constraints ($d_x = 2$). The baselines are Full Replan, static Top-$K$ ($K \in \{8, 64\}$), threshold sweeps of the norm trigger ($\Delta x$-Switch), a Mahalanobis trigger, a survivor-gradient trigger ($\max_{s\in\mathcal{S}}|g_s^\top\Delta| > \tau$), and a survivor-cost trigger. Three ablations remove one ingredient each: \texttt{Linear-NoDecomp} applies a conformal first-order bound to the total cost without separating the barrier, \texttt{Zero-Margin Decomp} drops the remainder ($q = 0$), and \texttt{Zero-Order} uses the scalar factor $L_f^h$.

\begin{table*}[!t]
\centering
\caption{Open-loop re-screening on the three state-space benchmarks (60 test episodes $\times$ 8 updates; $A{=}256$, $K{=}8$, $H{=}12$). Rollouts: mean rollouts per update. Pruned: share of the $A{-}K{=}248$ non-survivors that are not re-evaluated. Miss: share of the 480 updates on which the returned action is not a minimizer. Safe threshold gates use the cheapest setting with Miss $\le 2.5\%$, selected on the test episodes (which favors the baselines). Mahalanobis and budget-matched norm triggers behave like $\Delta x$-Switch (Fig.~\ref{fig:pareto}). sw: number of switch updates; bar: share of switches involving a barrier.}
\label{tab:multienv}
\scriptsize\setlength{\tabcolsep}{4.5pt}\renewcommand{\arraystretch}{0.86}
\begin{tabular}{lrrrrr}
\toprule
Method & Rollouts $\downarrow$ & Pruned $\uparrow$ & Miss \% $\downarrow$ & Mean Reg. $\downarrow$ & Max Reg. $\downarrow$ \\
\midrule
\multicolumn{6}{l}{\textit{(A) Unicycle corridor, $d_x{=}4$} ($L_f=1.18, H_f=0.14$; sw 127/480, bar 100.0\%)} \\
  Full Replan & 256.0 & 0.0\% & 0.00\% & 0.0000 & 0.00 \\
  Top-$K$ Static ($K{=}8$) & 8.0 & 100.0\% & 26.46\% & 0.5750 & 20.31 \\
  Top-$K$ Static ($K{=}64$) & 64.0 & 77.4\% & 6.67\% & 0.1087 & 5.22 \\
  $\Delta x$-Switch (safe $\le 2.5\%$) & 182.6 & 29.6\% & 1.67\% & 0.0054 & 0.86 \\
  Top-$K$ Grad-Switch (safe) & 180.6 & 30.4\% & 2.29\% & 0.0231 & 5.94 \\
  Survivor-Cost-Jump ($\tau{=}0.05$) & 150.6 & 42.5\% & 8.33\% & 0.1006 & 2.89 \\
  Linear-NoDecomp (Conf., $\alpha{=}0.05$) & 135.6 & 48.5\% & 0.00\% & 0.0000 & 0.00 \\
  Zero-Margin Decomp ($q{=}0$) & 11.4 & 98.6\% & 0.00\% & 0.0000 & 0.00 \\
  Zero-Order Lipschitz Cert. & 232.2 & 9.6\% & 0.00\% & 0.0000 & 0.00 \\
  \textbf{Cert-Det (ours)} & 22.9 & 94.0\% & 0.00\% & 0.0000 & 0.00 \\
  \textbf{Cert-Conf ($\alpha{=}0.05$, ours)} & 11.7 & 98.5\% & 0.00\% & 0.0000 & 0.00 \\
  \textbf{Cert-Conf (Ep.-Max, ours)} & 11.7 & 98.5\% & 0.00\% & 0.0000 & 0.00 \\
\midrule
\multicolumn{6}{l}{\textit{(B) Two-link arm, $d_x{=}4$, non-convex cost} ($L_f=1.22, H_f=0.09$; sw 69/480, bar 1.4\%)} \\
  Full Replan & 256.0 & 0.0\% & 0.00\% & 0.0000 & 0.00 \\
  Top-$K$ Static ($K{=}8$) & 8.0 & 100.0\% & 14.38\% & 0.0386 & 2.03 \\
  Top-$K$ Static ($K{=}64$) & 64.0 & 77.4\% & 1.46\% & 0.0035 & 0.91 \\
  $\Delta x$-Switch (safe $\le 2.5\%$) & 107.7 & 59.8\% & 1.46\% & 0.0008 & 0.22 \\
  Top-$K$ Grad-Switch (safe) & 202.3 & 21.7\% & 1.25\% & 0.0011 & 0.23 \\
  Survivor-Cost-Jump ($\tau{=}0.05$) & 133.6 & 49.4\% & 6.04\% & 0.0143 & 1.50 \\
  Linear-NoDecomp (Conf., $\alpha{=}0.05$) & 20.5 & 95.0\% & 0.00\% & 0.0000 & 0.00 \\
  Zero-Margin Decomp ($q{=}0$) & 16.8 & 96.5\% & 0.21\% & 0.0000 & 0.00 \\
  Zero-Order Lipschitz Cert. & 256.0 & 0.0\% & 0.00\% & 0.0000 & 0.00 \\
  \textbf{Cert-Det (ours)} & 146.8 & 44.0\% & 0.00\% & 0.0000 & 0.00 \\
  \textbf{Cert-Conf ($\alpha{=}0.05$, ours)} & 20.5 & 95.0\% & 0.00\% & 0.0000 & 0.00 \\
  \textbf{Cert-Conf (Ep.-Max, ours)} & 29.0 & 91.5\% & 0.00\% & 0.0000 & 0.00 \\
\midrule
\multicolumn{6}{l}{\textit{(C) Gymnasium pendulum, $d_x{=}2$} ($L_f=2.43, H_f=1.32$; sw 146/480, bar 31.5\%)} \\
  Full Replan & 256.0 & 0.0\% & 0.00\% & 0.0000 & 0.00 \\
  Top-$K$ Static ($K{=}8$) & 8.0 & 100.0\% & 30.42\% & 1.2085 & 58.87 \\
  Top-$K$ Static ($K{=}64$) & 64.0 & 77.4\% & 6.88\% & 0.1727 & 30.49 \\
  $\Delta x$-Switch (safe $\le 2.5\%$) & 240.5 & 6.2\% & 0.42\% & 0.0010 & 0.43 \\
  Top-$K$ Grad-Switch (safe) & 237.4 & 7.5\% & 2.29\% & 0.0270 & 10.57 \\
  Survivor-Cost-Jump ($\tau{=}0.05$) & 157.8 & 39.6\% & 5.83\% & 0.0947 & 17.20 \\
  Linear-NoDecomp (Conf., $\alpha{=}0.05$) & 115.7 & 56.6\% & 0.00\% & 0.0000 & 0.00 \\
  Zero-Margin Decomp ($q{=}0$) & 22.5 & 94.2\% & 0.00\% & 0.0000 & 0.00 \\
  Zero-Order Lipschitz Cert. & 256.0 & 0.0\% & 0.00\% & 0.0000 & 0.00 \\
  \textbf{Cert-Det (ours)} & 183.8 & 29.1\% & 0.00\% & 0.0000 & 0.00 \\
  \textbf{Cert-Conf ($\alpha{=}0.05$, ours)} & 51.2 & 82.6\% & 0.00\% & 0.0000 & 0.00 \\
  \textbf{Cert-Conf (Ep.-Max, ours)} & 53.7 & 81.6\% & 0.00\% & 0.0000 & 0.00 \\
\bottomrule
\end{tabular}
\end{table*}

We draw four conclusions from Table~\ref{tab:multienv}. First, \texttt{Cert-Det} has no bound violation in $368{,}640$ candidate evaluations, at zero tolerance (the largest value of $\underline{Q}_a^{\mathrm{det}} - Q_a$ is \RDetSlackUni{}, \RDetSlackArm{}, and \RDetSlackPend{}), and prunes \RUniDetPruned{}, \RArmDetPruned{}, and \RPendDetPruned{} of the non-survivors; the \texttt{Zero-Order} certificate prunes $9.6\%$, $0\%$, and $0\%$. Second, separating the barrier matters when barriers are active: \texttt{Linear-NoDecomp} needs \RUniNoDecompEvals{} and \RPendNoDecompEvals{} rollouts on the unicycle and pendulum against \RUniConfEvals{} and \RPendConfEvals{} for \texttt{Cert-Conf}, while both need $20.5$ on the arm, where barriers are rarely involved. Third, the remainder is necessary: without it, joint coverage falls to $74.8\%$, $81.0\%$, and $1.0\%$, and a switch is missed on the arm. \texttt{Cert-Conf} misses no switch; on the arm, per-update calibration covers $48$ of $60$ episodes simultaneously over all 8 updates, and episode-maximum calibration raises this to $60/60$ at a pruning rate of $91.5\%$. Fourth, the cheapest norm trigger with at most $2.5\%$ missed updates needs \RUniDxSafeEvals{}, \RArmDxSafeEvals{}, and \RPendDxSafeEvals{} rollouts, i.e., $4.7$--$15.6$ times more than \texttt{Cert-Conf} ($p < 10^{-10}$), and the survivor-gradient trigger needs $180.6$--$237.4$. Even static $K = 64$ misses $1.5$--$6.9\%$ of the updates. Evaluating all 256 bounds takes \RBoundUsMin{}--\RBoundUsMax{}~$\mu$s per update (median).

\subsection{Quadrotor and Latent World Model}
\label{sec:exp_highdim}

Two further benchmarks test higher dimensions and latent planning under the same protocol.
(D)~\emph{Quadrotor} ($d_x = 12$, $d_u = 4$): rigid-body dynamics with an inner attitude loop, integrated with a midpoint rule at $\Delta t = 0.08$~s, two spherical obstacles that change per episode, altitude limits $p_z \in [0.45, 1.95]$~m, and tilt limits $|\phi|, |\theta| \le 0.42$~rad. The residual tanh model used in Table~\ref{tab:highdim_latent} has one hidden layer of width 256 and reaches a one-step RMSE of $0.0345$ and a 12-step position RMSE of $0.212$~m on held-out data; the two-layer model used in Sections~\ref{sec:exp_wallclock}--\ref{sec:exp_closedloop} reaches \RQuadRmseOne{} and \RQuadRmseTwelve{}~m. Updates perturb all 12 states, and $98.8\%$ of the $164$ switches involve a barrier.
(E)~\emph{Latent world model} ($d_o = 32$, $d_z = 16$, $d_u = 2$): the corridor task observed through 32 nonlinear channels (trigonometric pose features, range--bearing readings of the obstacles, and 12 mixed redundant channels) with observation noise $\sigma_o = 0.015$. An encoder, latent residual dynamics, a cost head, and a two-obstacle clearance head are trained jointly with a four-step latent consistency loss. On 12-step held-out rollouts from noise-free initial observations, the model of Table~\ref{tab:highdim_latent} (one-layer latent dynamics) reaches $R^2 = \RLatCostRTwoOne{}$ for the cost and an MAE of \RLatClrMaeOne{}~m for the clearance, and the two-layer model of Section~\ref{sec:exp_wallclock} reaches \RLatCostRTwoTwo{} and \RLatClrMaeTwo{}~m; $98.9\%$ of the $88$ switches involve the learned clearance.

\begin{table*}[!t]
\centering
\caption{Open-loop re-screening on the 12-D quadrotor and the 32-D$\to$16-D latent world model (protocol and conventions as in Table~\ref{tab:multienv}). Cov.: share of updates on which the lower bound holds jointly for all candidates.}
\label{tab:highdim_latent}
\scriptsize\setlength{\tabcolsep}{4.2pt}\renewcommand{\arraystretch}{0.86}
\begin{tabular}{lrrrrrr}
\toprule
Method & Rollouts $\downarrow$ & Pruned $\uparrow$ & Miss \% $\downarrow$ & Mean Reg. $\downarrow$ & Max Reg. $\downarrow$ & Cov. $\uparrow$ \\
\midrule
\multicolumn{7}{l}{\textit{(D) Quadrotor, $d_x{=}12$} ($L_f=2.32, H_f=1.98$, 1-step RMSE $=0.0345$; sw 164/480, bar 98.8\%)} \\
  Full Replan & 256.0 & 0.0\% & 0.00\% & 0.0000 & 0.00 & -- \\
  Top-$K$ Static ($K{=}8$) & 8.0 & 100.0\% & 34.17\% & 0.4546 & 17.17 & -- \\
  Top-$K$ Static ($K{=}64$) & 64.0 & 77.4\% & 12.92\% & 0.1281 & 15.27 & -- \\
  $\Delta x$-Switch (12D state, safe) & 233.3 & 9.2\% & 1.67\% & 0.0093 & 0.92 & -- \\
  Mahalanobis-Switch (safe) & 233.3 & 9.2\% & 1.46\% & 0.0081 & 1.21 & -- \\
  Top-$K$ Grad-Switch (safe) & 228.6 & 11.0\% & 1.46\% & 0.0083 & 1.82 & -- \\
  Linear-NoDecomp (Conf., $\alpha{=}0.05$) & 195.3 & 24.5\% & 0.00\% & 0.0000 & 0.00 & 92.9\% \\
  Zero-Margin Decomp ($q{=}0$) & 14.7 & 97.3\% & 0.00\% & 0.0000 & 0.00 & 85.0\% \\
  Zero-Order Lipschitz Cert. & 256.0 & 0.0\% & 0.00\% & 0.0000 & 0.00 & -- \\
  \textbf{Cert-Det (ours)} & 256.0 & 0.0\% & 0.00\% & 0.0000 & 0.00 & 100.0\% \\
  \textbf{Cert-Conf ($\alpha{=}0.05$, ours)} & 17.0 & 96.4\% & 0.00\% & 0.0000 & 0.00 & 98.8\% \\
  \textbf{Cert-Conf (Ep.-Max, ours)} & 18.9 & 95.6\% & 0.00\% & 0.0000 & 0.00 & 100.0\% \\
\midrule
\multicolumn{7}{l}{\textit{(E) Latent world model, $d_o{=}32$, $d_z{=}16$} ($L_f=1.83, H_f=0.72$, 12-step $R^2=0.933$; sw 88/480, bar 98.9\%)} \\
  Full Replan & 256.0 & 0.0\% & 0.00\% & 0.0000 & 0.00 & -- \\
  Top-$K$ Static ($K{=}8$) & 8.0 & 100.0\% & 18.33\% & 0.3553 & 10.27 & -- \\
  Top-$K$ Static ($K{=}64$) & 64.0 & 77.4\% & 2.29\% & 0.0234 & 3.68 & -- \\
  $\Delta o$-Switch (32D obs, safe) & 175.9 & 32.3\% & 1.46\% & 0.0313 & 4.21 & -- \\
  $\Delta z$-Switch (16D latent, safe) & 207.9 & 19.4\% & 0.83\% & 0.0163 & 4.21 & -- \\
  Mahalanobis-Switch (safe) & 197.1 & 23.8\% & 1.46\% & 0.0168 & 2.84 & -- \\
  Top-$K$ Grad-Switch (safe) & 176.9 & 31.9\% & 1.46\% & 0.0093 & 1.28 & -- \\
  Linear-NoDecomp (Conf., $\alpha{=}0.05$) & 28.6 & 91.7\% & 0.00\% & 0.0000 & 0.00 & 87.9\% \\
  Zero-Margin Decomp ($q{=}0$) & 9.6 & 99.4\% & 4.17\% & 0.0214 & 2.64 & 0.4\% \\
  Zero-Order Lipschitz Cert. & 256.0 & 0.0\% & 0.00\% & 0.0000 & 0.00 & -- \\
  \textbf{Cert-Det (ours)} & 252.9 & 1.3\% & 0.00\% & 0.0000 & 0.00 & 100.0\% \\
  \textbf{Cert-Conf ($\alpha{=}0.05$, ours)} & 20.8 & 94.9\% & 0.00\% & 0.0000 & 0.00 & 98.1\% \\
  \textbf{Cert-Conf (Ep.-Max, ours)} & 23.5 & 93.7\% & 0.00\% & 0.0000 & 0.00 & 100.0\% \\
\bottomrule
\end{tabular}
\end{table*}

\begin{figure*}[!t]
  \centering
  \includegraphics[width=\textwidth]{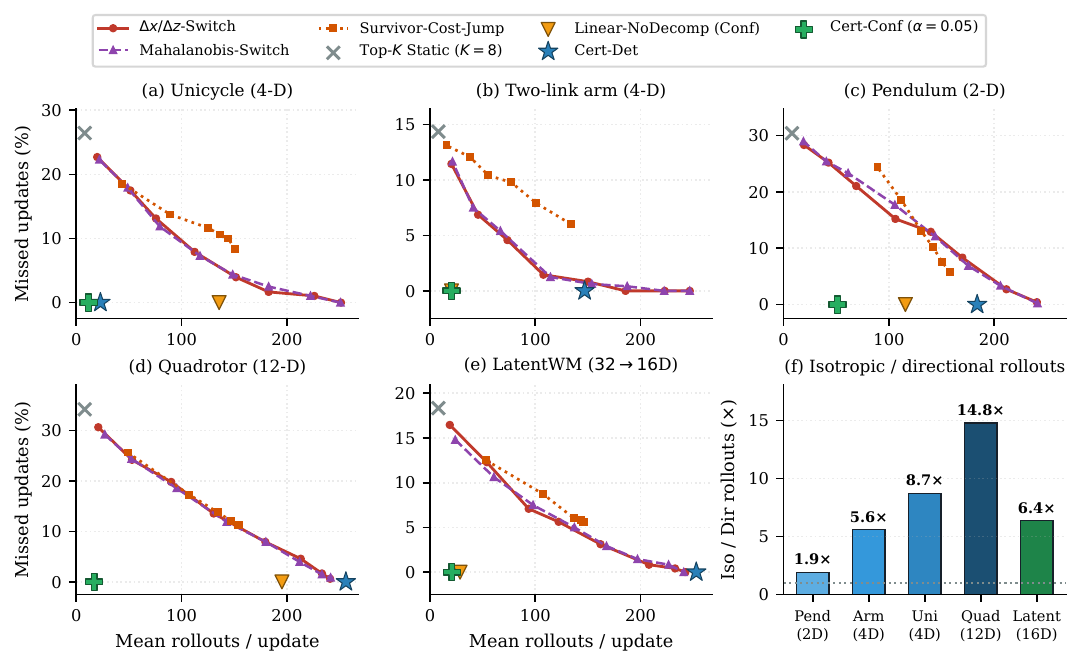}
  \caption{(a)--(e)~Mean rollouts per update versus the share of updates with a missed switch for threshold sweeps of the trigger baselines and for the certificates on the five benchmarks. (f)~Ratio of rollouts between the isotropic and directional versions of \texttt{Cert-Conf} (Table~\ref{tab:direction}).}
  \label{fig:pareto}
\end{figure*}

Table~\ref{tab:highdim_latent} shows the limits of the deterministic certificate and the value of the conformal one. \texttt{Cert-Det} remains sound (no violation at zero tolerance) but prunes $0.0\%$ on the quadrotor and $1.3\%$ on the latent model, because the second-order remainders grow with $\|\Delta_m\|_2^2$. \texttt{Cert-Conf} uses the same directional terms and prunes \RQuadConfPruned{} and \RLatConfPruned{} of the non-survivors (\RQuadConfEvals{} and \RLatConfEvals{} rollouts per update), misses none of the $252$ switches, and covers \RQuadConfCov{} and \RLatConfCov{} of updates jointly; with episode-maximum calibration all test episodes are covered at \RQuadEpMaxPruned{} and \RLatEpMaxPruned{} pruning. On the quadrotor, the cheapest safe norm trigger needs \RQuadDxSafeEvals{} rollouts (\RQuadDxGain{} more), the survivor-gradient trigger \RQuadGradSafeEvals{}, and \texttt{Linear-NoDecomp} \RQuadNoDecompEvals{}. On the latent model, norm triggers on the observation and on the latent state need \RLatDoSafeEvals{} and \RLatDzSafeEvals{}. \texttt{Linear-NoDecomp} is closer here (\RLatDecompGain{} more rollouts); its coverage in this calibration draw ($87.9\%$) is below the nominal $95\%$ but within the finite-sample variability of split conformal with $N_{\mathrm{cal}} = 60$, whereas \texttt{Cert-Conf}, with two scores at level $\alpha/2$, uses the calibration maximum and is more conservative. Finally, \texttt{Zero-Margin Decomp} covers \RLatZmCov{} and misses \RLatZmUpdMiss{} of updates (maximum regret \RLatZmMaxReg{}).

\subsection{Directionality Ablation}
\label{sec:exp_dir}

Table~\ref{tab:direction} isolates Theorem~\ref{thm:1}(c). We keep nominal rollouts, remainders, and quantiles fixed and replace only the directional terms by their Cauchy--Schwarz worst cases, which yields valid but isotropic certificates. The isotropic version of \texttt{Cert-Conf} needs \RPendDirGainConf{} ($d = 2$), \RArmDirGainConf{} and \RUniDirGainConf{} ($d = 4$), \RQuadDirGainConf{} ($d = 12$), and \RLatDirGainConf{} ($d_z = 16$) more rollouts, with more rollouts in every one of the 60 episodes on each benchmark ($p < 10^{-10}$). The ratio tends to grow with the dimension, but it also depends on the gradient geometry (Theorem~\ref{thm:1}(c)): it differs between the two 4-D benchmarks and is smaller for the latent model than for the quadrotor. The last row ranks the pruned candidates by their zero-margin linear prediction and re-evaluates a number fixed in hindsight to match \texttt{Cert-Conf}. This ranking finds every switch on three benchmarks but misses \RRankPendMiss{} of updates on the pendulum and \RLatRankMiss{} on the latent model. The linear prediction is thus a good ranking signal, and \texttt{Zero-Margin Decomp} in Tables~\ref{tab:multienv} and~\ref{tab:highdim_latent} needs about as many rollouts as \texttt{Cert-Conf}; what the certificate adds is a per-update budget chosen without hindsight and a coverage guarantee, without which misses occur on the arm and the latent model.

\begin{table*}[!t]
\centering
\caption{Directionality ablation. The isotropic variants use the same nominal rollouts and remainder terms but replace each directional term $g^\top\Delta$ by $-\|g\|_2\|\Delta\|_2$. The last row ranks pruned candidates by the zero-margin linear prediction and re-evaluates a post hoc number $J$ equal to the mean of \texttt{Cert-Conf}; it is a reference, not a deployable method.}
\label{tab:direction}
\scriptsize\setlength{\tabcolsep}{3.2pt}\renewcommand{\arraystretch}{0.94}
\begin{tabular}{lrrrrrrrrrr}
\toprule
 & \multicolumn{2}{c}{Pend.\ ($2$D)} & \multicolumn{2}{c}{Arm ($4$D)} & \multicolumn{2}{c}{Uni.\ ($4$D)} & \multicolumn{2}{c}{Quad.\ ($12$D)} & \multicolumn{2}{c}{Latent ($16$D)} \\
\cmidrule(lr){2-3}\cmidrule(lr){4-5}\cmidrule(lr){6-7}\cmidrule(lr){8-9}\cmidrule(lr){10-11}
Method & Roll. & Miss & Roll. & Miss & Roll. & Miss & Roll. & Miss & Roll. & Miss \\
\midrule
  \textbf{Cert-Det} (directional) & 183.8 & 0.00\% & 146.8 & 0.00\% & 22.9 & 0.00\% & 256.0 & 0.00\% & 252.9 & 0.00\% \\
  Cert-Det, isotropic lin. & 189.3 & 0.00\% & 190.6 & 0.00\% & 114.7 & 0.00\% & 256.0 & 0.00\% & 253.3 & 0.00\% \\ \midrule
  \textbf{Cert-Conf} (directional) & 51.2 & 0.00\% & 20.5 & 0.00\% & 11.7 & 0.00\% & 17.0 & 0.00\% & 20.8 & 0.00\% \\
  Cert-Conf, isotropic lin. & 98.7 & 0.00\% & 114.7 & 0.00\% & 102.2 & 0.00\% & 251.7 & 0.00\% & 132.0 & 0.00\% \\ \midrule
  Rank top-$J$, oracle $J$ & 52.0 & 0.21\% & 21.0 & 0.00\% & 12.0 & 0.00\% & 17.0 & 0.00\% & 21.0 & 0.21\% \\
\bottomrule
\end{tabular}
\end{table*}

\subsection{End-to-End Latency}
\label{sec:exp_wallclock}

\begin{figure*}[!t]
  \centering
  \includegraphics[width=\textwidth]{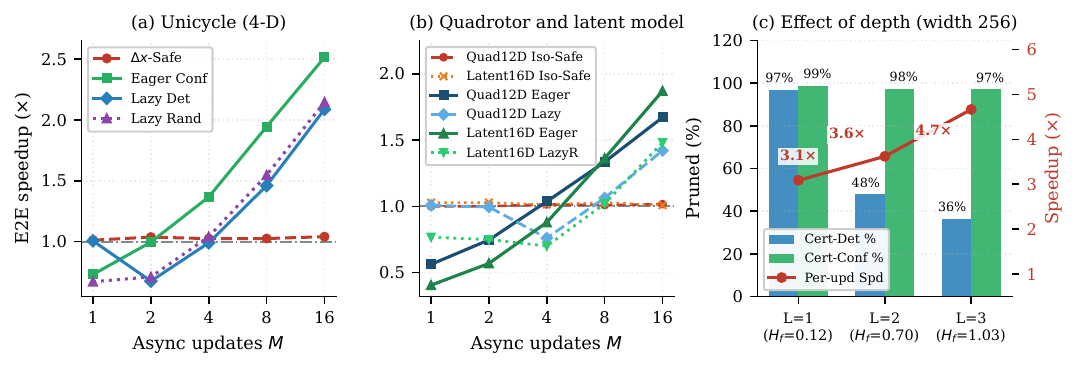}
  \caption{(a)~End-to-end speedup over Full Replan versus the number of updates $M$ on the unicycle (two hidden layers). (b)~The same for the quadrotor and the latent model, with encoding included. (c)~Pruning rate versus network depth on the unicycle (width 256, $H{=}12$).}
  \label{fig:wallclock}
\end{figure*}

Table~\ref{tab:wallclock} and Fig.~\ref{fig:wallclock} report the latency of a full planning cycle, including the Stage-1 rollout, encoding (latent model), preparation, screening, and fallback rollouts, on models of width 256 with random execution order over 30 test episodes. The safe norm trigger gives at most $1.04\times$ on two-layer models. With eager preparation, \texttt{Cert-Conf} reaches \RLTwoEagerEight{} and \RLTwoEagerSixteen{} at $M = 8$ and $16$ on the unicycle, \RQuadEagerEight{} and \RQuadEagerSixteen{} on the quadrotor, and \RLatEagerEight{} and \RLatEagerSixteen{} on the latent model. Preparation does not pay off for small $M$: at $M = 1$ eager preparation is slower than Full Replan (\RLTwoEagerOne{}, \RQuadEagerOne{}, \RLatEagerOne{}). The deterministic lazy rule of Theorem~\ref{thm:4} removes this loss (\RLTwoLazyOne{}, \RQuadLazyOne{}, \RLatLazyOne{} at $M = 1$) at the price of slowdowns for intermediate $M$, where it prepares late ($0.68$--$0.87\times$ for $M = 2$--$8$, Table~\ref{tab:wallclock}), as expected from its competitive ratio of $2$; it reaches \RLTwoLazySixteen{}, \RQuadLazySixteen{}, and \RLatLazySixteen{} at $M = 16$. On the one-layer unicycle model, \texttt{Cert-Det} gives \RLOneDetSixteen{} at $M = 16$ with a deterministic guarantee. Increasing the depth from one to three layers raises $H_f$ from $0.12$ to $1.03$ and lowers the pruning of \texttt{Cert-Det} from \RDepthOneDetPruned{} to \RDepthThreeDetPruned{}, while \texttt{Cert-Conf} keeps at least \RDepthThreeConfPruned{} (Fig.~\ref{fig:wallclock}c). Across horizons $H \in \{6, 10, 12, 16, 20\}$ (one layer), \texttt{Cert-Det} prunes $87.1$--$96.5\%$ and \texttt{Cert-Conf} $93.5$--$99.6\%$, without misses; in this range longer horizons did not reduce pruning.

\begin{table*}[!t]
\centering
\caption{Mean end-to-end latency per planning cycle in ms (speedup over Full Replan) versus the number of updates $M$; 30 test episodes, randomized execution order, one CPU thread. Timings include the Stage-1 rollout, preparation, screening, fallback rollouts and, for the latent model, encoding of every observation.}
\label{tab:wallclock}
\scriptsize\setlength{\tabcolsep}{4.0pt}\renewcommand{\arraystretch}{0.86}
\begin{tabular}{lccccc}
\toprule
Method & $M{=}1$ & $M{=}2$ & $M{=}4$ & $M{=}8$ & $M{=}16$ \\
\midrule
\multicolumn{6}{l}{\textit{Unicycle, $d_x{=}4$, one hidden layer (width 256)} ($C_{\mathrm{prep}}=3.5$~ms)} \\
  Full Replan & 5.2 (1.00$\times$) & 7.9 (1.00$\times$) & 13.3 (1.00$\times$) & 24.1 (1.00$\times$) & 44.4 (1.00$\times$) \\
  $\Delta x$-Switch (0\% miss) & 5.2 (1.01$\times$) & 7.7 (1.02$\times$) & 12.7 (1.05$\times$) & 23.3 (1.04$\times$) & 43.1 (1.03$\times$) \\
  Cert-Det (Eager, 0\% reg.) & 10.8 (0.48$\times$) & 12.0 (0.66$\times$) & 14.4 (0.92$\times$) & 19.5 (1.23$\times$) & 28.3 (1.57$\times$) \\
  \textbf{Cert-Conf (Eager)} & 6.9 (0.76$\times$) & 7.8 (1.01$\times$) & 9.4 (1.41$\times$) & 13.3 (1.82$\times$) & 19.4 (2.28$\times$) \\
  \textbf{Cert-Conf (Lazy Det.)} & 5.4 (0.98$\times$) & 11.3 (0.70$\times$) & 13.1 (1.01$\times$) & 16.8 (1.44$\times$) & 23.2 (1.92$\times$) \\
\midrule
\multicolumn{6}{l}{\textit{Unicycle, $d_x{=}4$, two hidden layers} ($C_{\mathrm{prep}}=6.8$~ms)} \\
  Full Replan & 9.5 (1.00$\times$) & 14.7 (1.00$\times$) & 23.8 (1.00$\times$) & 42.1 (1.00$\times$) & 80.6 (1.00$\times$) \\
  $\Delta x$-Switch (0\% miss) & 9.3 (1.01$\times$) & 14.1 (1.04$\times$) & 23.2 (1.02$\times$) & 41.1 (1.03$\times$) & 77.4 (1.04$\times$) \\
  \textbf{Cert-Conf (Eager)} & 12.9 (0.73$\times$) & 14.7 (1.00$\times$) & 17.4 (1.37$\times$) & 21.7 (1.94$\times$) & 32.1 (2.51$\times$) \\
  \textbf{Cert-Conf (Lazy Det.)} & 9.4 (1.01$\times$) & 21.7 (0.68$\times$) & 24.0 (0.99$\times$) & 28.9 (1.46$\times$) & 38.6 (2.09$\times$) \\
\midrule
\multicolumn{6}{l}{\textit{Quadrotor, $d_x{=}12$, two hidden layers} ($C_{\mathrm{prep}}=10.1$~ms)} \\
  Full Replan & 9.8 (1.00$\times$) & 14.6 (1.00$\times$) & 24.8 (1.00$\times$) & 43.9 (1.00$\times$) & 83.1 (1.00$\times$) \\
  $\Delta x$-Switch (safe) & 9.8 (1.00$\times$) & 14.6 (1.00$\times$) & 24.4 (1.01$\times$) & 43.5 (1.01$\times$) & 81.8 (1.02$\times$) \\
  \textbf{Cert-Conf (Eager)} & 17.4 (0.56$\times$) & 19.6 (0.75$\times$) & 23.9 (1.04$\times$) & 32.9 (1.34$\times$) & 49.8 (1.67$\times$) \\
  \textbf{Cert-Conf (Lazy Det.)} & 9.7 (1.01$\times$) & 14.7 (0.99$\times$) & 32.5 (0.76$\times$) & 41.3 (1.06$\times$) & 58.5 (1.42$\times$) \\
\midrule
\multicolumn{6}{l}{\textit{Latent model, $d_z{=}16$, two hidden layers, encoder included} ($C_{\mathrm{prep}}=22.5$~ms)} \\
  Full Replan & 12.0 (1.00$\times$) & 17.9 (1.00$\times$) & 29.1 (1.00$\times$) & 52.9 (1.00$\times$) & 100.7 (1.00$\times$) \\
  $\Delta z$-Switch (safe) & 11.6 (1.03$\times$) & 17.4 (1.03$\times$) & 28.7 (1.01$\times$) & 51.4 (1.03$\times$) & 99.9 (1.01$\times$) \\
  \textbf{Cert-Conf (Eager)} & 29.5 (0.41$\times$) & 31.5 (0.57$\times$) & 33.1 (0.88$\times$) & 38.9 (1.36$\times$) & 53.9 (1.87$\times$) \\
  \textbf{Cert-Conf (Lazy Det.)} & 12.1 (0.99$\times$) & 17.8 (1.01$\times$) & 29.4 (0.99$\times$) & 61.1 (0.87$\times$) & 75.0 (1.34$\times$) \\
\bottomrule
\end{tabular}
\end{table*}

\subsection{Closed-Loop Control}
\label{sec:exp_closedloop}

We run receding-horizon control with two-layer models on the true unicycle dynamics (40 episodes, 10 cycles), on Gymnasium \texttt{Pendulum-v1} (40 episodes, 12 cycles), and on the quadrotor (30 episodes, 8 cycles). Each cycle receives $M = 6$ updates and must hold a decision after each of them; in this protocol the first two steps of the candidate held after the last update are executed. The reported time is therefore the cost of producing all six decisions; Section~\ref{sec:exp_reinvest} measures the latency per update and compares it with re-scoring only once before actuation. We compare matched closed-loop calibration (CL-Cal) with an out-of-distribution setting that reuses open-loop quantiles (OOD-Cal), and audit the joint bound over all pruned candidates on all $6{,}720$ updates in a separate pass.

\begin{table*}[!t]
\centering
\caption{Closed-loop receding-horizon control with $M{=}6$ updates per cycle and two-step execution. Ex.: per-episode excess task cost over Full Replan (mean and maximum). Contact: episodes with at least one step inside an obstacle or constraint set. Time: mean episode latency for producing a decision after every update (speedup), randomized execution order. Calibration uses one closed-loop update per calibration episode (CL-Cal) or open-loop start states (OOD-Cal).}
\label{tab:closedloop}
\scriptsize\setlength{\tabcolsep}{4.0pt}\renewcommand{\arraystretch}{0.88}
\begin{tabular}{lrrrrrr}
\toprule
Method & Cost & Mean Ex. & Max Ex. & Contact & Rollouts & Time [ms] (Spd.) \\
\midrule
\multicolumn{7}{l}{\textit{Unicycle, $d_x{=}4$} (40 eps, 10 cycles $\times$ 2 steps, $M{=}6$, L2-256)} \\
  Full Replan & 40.03 & +0.00 & +0.00 & 70.0\% & 17,920 & 339.9 (1.00$\times$) \\
  Top-$K$ Static & 41.03 & +1.00 & +6.48 & 70.0\% & 3,040 & 91.6 (3.71$\times$) \\
  $\Delta x$-Switch (fast) & 40.22 & +0.19 & +3.33 & 70.0\% & 7,200 & 161.3 (2.11$\times$) \\
  $\Delta x$-Switch (safe) & 40.03 & +0.00 & +0.00 & 70.0\% & 16,878 & 323.8 (1.05$\times$) \\
  Survivor-Cost-Jump & 40.04 & +0.00 & +2.06 & 60.0\% & 8,922 & 205.2 (1.66$\times$) \\
  \textbf{Cert-Conf (CL-Cal, ours)} & 40.03 & +0.00 & +0.00 & 70.0\% & 3,847 & 208.9 (1.63$\times$) \\
  Cert-Conf (OOD-Cal, stress) & 40.03 & +0.00 & +0.00 & 70.0\% & 3,712 & 204.3 (1.66$\times$) \\
\midrule
\multicolumn{7}{l}{\textit{Gymnasium Pendulum-v1, $d_x{=}2$} (40 eps, 12 cycles $\times$ 2 steps, $M{=}6$, L2-256)} \\
  Full Replan & 184.51 & +0.00 & +0.00 & 72.5\% & 21,504 & 398.1 (1.00$\times$) \\
  Top-$K$ Static & 187.81 & +3.30 & +52.09 & 77.5\% & 3,648 & 104.5 (3.81$\times$) \\
  $\Delta x$-Switch (fast) & 185.63 & +1.12 & +38.22 & 72.5\% & 8,509 & 187.6 (2.12$\times$) \\
  $\Delta x$-Switch (safe) & 184.51 & +0.00 & +0.01 & 72.5\% & 20,506 & 382.3 (1.04$\times$) \\
  Survivor-Cost-Jump & 184.17 & -0.35 & +7.51 & 72.5\% & 13,363 & 287.3 (1.39$\times$) \\
  \textbf{Cert-Conf (CL-Cal, ours)} & 184.51 & +0.00 & +0.00 & 72.5\% & 8,082 & 308.6 (1.29$\times$) \\
  Cert-Conf (OOD-Cal, stress) & 184.51 & +0.00 & +0.00 & 72.5\% & 8,027 & 308.5 (1.29$\times$) \\
\midrule
\multicolumn{7}{l}{\textit{Quadrotor, $d_x{=}12$} (30 eps, 8 cycles $\times$ 2 steps, $M{=}6$, L2-256)} \\
  Full Replan & 56.31 & +0.00 & +0.00 & 73.3\% & 14,336 & 271.8 (1.00$\times$) \\
  Top-$K$ Static & 54.74 & -1.58 & +0.82 & 63.3\% & 2,432 & 87.8 (3.09$\times$) \\
  $\Delta x$-Switch (safe) & 56.31 & +0.00 & +0.00 & 73.3\% & 13,947 & 265.5 (1.02$\times$) \\
  \textbf{Cert-Conf (CL-Cal, ours)} & 56.31 & +0.00 & +0.00 & 73.3\% & 3,337 & 233.6 (1.16$\times$) \\
\bottomrule
\end{tabular}
\end{table*}

With CL-Cal, the joint bound fails on \RClUniConfBv{}, \RClPendConfBv{}, and \RClQuadConfBv{} of updates (nominal level $5\%$), no decision differs from Full Replan, and the episode costs coincide, at speedups of \RClUniConfSpd{}, \RClPendConfSpd{}, and \RClQuadConfSpd{}. These speedups are smaller than the open-loop ones at $M=6$ because each cycle includes a full Stage-1 rollout and preparation. With OOD-Cal the bound fails on \RClUniOodBv{} of the unicycle updates, more than three times the nominal level, although no decision changed in this run; calibration must match the deployment distribution. The cheapest safe norm trigger gives $1.02$--$1.05\times$; on the pendulum, a faster norm threshold and static Top-$K$ incur excess costs of up to \RClPendDxFastMax{} and \RClPendTopkMax{}. Survivor-cost triggers and Top-$K$ occasionally reach a lower true cost than Full Replan because a decision that is suboptimal for the model happens to compensate for model error; this is not systematic and comes with large worst-case excess.

The contact column shows that the reference planner itself touches an obstacle or constraint set in $70$--$73\%$ of the episodes, for $1.5$ of $20$ steps on average on the unicycle. This reflects soft penalties, a fixed random library, and model error, not the screening, which reproduces the reference decisions. Section~\ref{sec:exp_reinvest} shows that an inflated planning radius reduces contacts and that a larger library lowers the cost.

\subsection{Response Latency, Safety Margin, and Library Size}
\label{sec:exp_reinvest}

The cycle times above count all six decisions of a cycle. For a controller that may be asked for an action at any time, the relevant quantity is the \emph{response latency}: the time from an update to a decision. We measure it on the unicycle and also test two standard remedies for the contacts, an inflated planning radius and a larger library. For every cycle we draw 1024 candidates from a separate random stream and use the first $A \in \{256, 512, 1024\}$, so that larger libraries contain the smaller ones and all arms face identical obstacles, updates, and noise. The planner either uses the physical obstacle radius or inflates it by $0.08$~m; contacts and the reported cost always use the physical radius. Each arm is calibrated separately (CL-Cal) and executed in random order within each of 40 new test episodes, which differ from those of Table~\ref{tab:closedloop} (Table~\ref{tab:reinvest}). As a reference that knows when the action is executed, we add Full Replan that re-scores the library only once, after the last update.

\begin{table}[!t]
\centering
\caption{Response latency, safety margin, and library size on the unicycle (40 closed-loop episodes, nested libraries). Resp.: time from an update to a decision in ms (mean / 95th percentile); the Stage-1 rollout and preparation at the start of a cycle are excluded here and included in Cycle, the total time relative to Full Replan with $A{=}256$. $\Delta$: mean true-cost difference to that reference (episodes better/worse). Contact: episodes with a step inside an obstacle / mean maximum penetration in cm. $^\dagger$Decides only after the last update, i.e., assumes the actuation time is known.}
\label{tab:reinvest}
\scriptsize\setlength{\tabcolsep}{2.2pt}\renewcommand{\arraystretch}{0.9}
\resizebox{\columnwidth}{!}{%
\begin{tabular}{lrrrr}
\toprule
Method & Resp. [ms] & Cycle & $\Delta$ (W/L) & Contact / cm \\
\midrule
\multicolumn{5}{l}{\textit{Unicycle, planning radius $r$}} \\
  Full, $A{=}256$ & 4.83 / 5.27 & 1.00 & -- & 57.5\% / 2.08 \\
  Full, last only$^\dagger$, $A{=}256$ & 4.82 / 5.21 & 0.14 & identical & 57.5\% / 2.08 \\
  Top-$K$, $A{=}256$ & 0.69 / 0.75 & 0.27 & $+1.45$ (7/31) & 65.0\% / 5.33 \\
  Cert-Conf, $A{=}256$ & 1.53 / 3.48 & 0.62 & identical & 57.5\% / 2.08 \\
  Cert-Conf, $A{=}512$ & 1.92 / 4.59 & 0.97 & $-0.67$ (34/6) & 52.5\% / 1.79 \\
  Full, $A{=}512$ & 9.00 / 9.59 & 1.86 & $-0.67$ (34/6) & 52.5\% / 1.79 \\
  Cert-Conf, $A{=}1024$ & 2.83 / 7.79 & 1.71 & $-1.02$ (34/6) & 52.5\% / 1.94 \\
\midrule
\multicolumn{5}{l}{\textit{Unicycle, planning radius $r + 0.08$~m}} \\
  Full, $A{=}256$ & 4.57 / 5.00 & 1.00 & -- & 10.0\% / 0.09 \\
  Full, last only$^\dagger$, $A{=}256$ & 4.58 / 4.98 & 0.14 & identical & 10.0\% / 0.09 \\
  Top-$K$, $A{=}256$ & 0.69 / 0.74 & 0.28 & $+1.20$ (13/24) & 32.5\% / 2.45 \\
  Cert-Conf, $A{=}256$ & 1.44 / 3.06 & 0.64 & identical & 10.0\% / 0.09 \\
  Cert-Conf, $A{=}512$ & 1.87 / 4.21 & 1.00 & $-0.56$ (32/8) & 5.0\% / 0.09 \\
  Full, $A{=}512$ & 8.61 / 9.17 & 1.88 & $-0.56$ (32/8) & 5.0\% / 0.09 \\
  Cert-Conf, $A{=}1024$ & 2.65 / 7.07 & 1.75 & $-1.02$ (34/6) & 7.5\% / 0.34 \\
\bottomrule
\end{tabular}}
\end{table}

Without a margin, contacts are shallow: the mean maximum penetration is \RReZFullDepth{}~cm for an obstacle radius of $34$~cm. The margin reduces the share of episodes with contact from \RReZFullContact{} to \RReEFullContact{}, at the price of a higher true cost (\RReEFullCost{} instead of \RReZFullCost{}). At every library size and margin, \texttt{Cert-Conf} reproduces the decisions of Full Replan with the same library in every episode, and the joint bound fails on at most \RReEBvMax{} of updates.

With $A = 256$, \texttt{Cert-Conf} answers an update in \RReZCCTwoResp{}~ms on average ($95$th percentile \RReZCCTwoRespP{}~ms) instead of \RReZFullResp{}~ms (\RReZFullRespP{}~ms). These figures assume that the Stage-1 rollout and preparation (about 12~ms per cycle at $A = 256$, roughly 2.5 full re-scorings) finish before the first update of the cycle arrives; an earlier update waits for them. With $A = 512$ its response latency is still below that of Full Replan with $A = 256$ (mean \RReZCCFiveResp{} and \RReECCFiveResp{}~ms; $95$th percentile \RReZCCFiveRespP{} and \RReECCFiveRespP{}~ms), while the larger library lowers the true cost by \RReZCCFiveDelta{} and \RReECCFiveDelta{} (better in \RReZCCFiveWins{} and \RReECCFiveWins{} episodes; $p = \RReZCCFiveP{}$ and $p = \RReECCFiveP{}$). With $A = 1024$ the mean response latency remains lower, but the $95$th percentile (\RReZCCTenRespP{}~ms) exceeds that of the reference. With the margin and $A = 512$, contacts occur in \RReECCFiveContact{} of the episodes (2 of 40), which we do not consider different from the $10.0\%$ of the reference.

The comparison changes if the actuation time is known in advance. Re-scoring only after the last update gives the same decisions in \RReZFlTwoTime{} of the cycle time of Full Replan, against \RReZCCTwoTime{} for \texttt{Cert-Conf}, because \texttt{Cert-Conf} must perform the Stage-1 rollout and preparation and answer every update. Its response latency at that one update, however, equals that of Full Replan. The certificates are therefore useful when decisions must be available after every update, not as a way to reduce the total computation of a planner with a fixed actuation schedule.

\subsection{Certificate Checking}
\label{sec:exp_verifier}

We emitted \RVerRealTotal{} certificates (320 unicycle, 40 quadrotor, 40 latent; half deterministic and half conformal, including updates with non-empty pruned sets) and constructed \RVerForgTotal{} manipulated certificates covering all six stages, such as non-finite values, tampered weights or calibration data, underestimated constants, overflow, and hidden violators among the pruned candidates. The checker accepted all genuine certificates and rejected every manipulated one at the intended stage without raising an exception, also with PyTorch unavailable (supplementary material).

\section{Discussion and Conclusion}
\label{sec:conclusion}

\textbf{Limitations.} (i)~The guarantees refer to a fixed library; if an update invalidates all candidates, new samples are needed. (ii)~\texttt{Cert-Det} relies on global curvature constants and becomes uninformative for deep models or $d \ge 12$; local bounds such as interval Hessians or semidefinite relaxations~\cite{fazlyab2019lipsdp} could extend its range. The bounds also require smooth activations; ReLU networks would need piecewise-linear analysis. (iii)~\texttt{Cert-Conf} assumes exchangeability between calibration and deployment; the OOD-Cal results show what happens otherwise, and adaptive conformal inference~\cite{gibbs2021adaptive} or a fallback to \texttt{Cert-Det} are options under drift. (iv)~Our models are multilayer perceptrons with at most three layers and $16$ latent dimensions, our benchmarks are custom rather than standard suites, and our timings use one CPU thread; image encoders, larger latent spaces such as those of TD-MPC2, standard benchmarks, and GPU kernels remain to be evaluated. (v)~If the actuation time is known in advance, re-scoring the library once just before it is cheaper than any per-update scheme; the certificates pay off when decisions are needed after every update. (vi)~The certificates preserve the decisions of the planner; they do not make an unsafe planner safe, and should be combined with low-level safety mechanisms.

\textbf{Conclusion.} Re-scoring a pruned library after a state update is a screening problem, and norm-based triggers are inefficient for it because the norm does not account for the direction of the innovation. Decomposed directional lower bounds, deterministic or conformal, keep the decision of full re-planning while re-evaluating a small fraction of the candidates, in state space and in latent space. The deterministic version suits shallow, low-dimensional models; the conformal version scales further under an exchangeability assumption. Together with lazy preparation and stand-alone checking, the approach shortens the response to each update, and the time saved can be spent on a larger library.

\section*{Acknowledgment}
The authors used AI assistants during this work: Google Antigravity agents assisted with software implementation, experiment orchestration, figure and table generation, and drafting and editing of the manuscript, and independent AI review agents were used to check proofs, code, certificates, and numerical tables. The authors directed the research, made all methodological decisions, verified the results, and take full responsibility for the content.

\bibliographystyle{IEEEtran}
\bibliography{references}

\appendices

\section{Proofs of Lemma~\ref{lem:lip}, Proposition~\ref{prop:latent}, and Theorem~\ref{thm:2}}
\label{app:proofs}

\subsection{Proof of Lemma~\ref{lem:lip} and Proposition~\ref{prop:latent}}
\begin{IEEEproof}
\emph{Lemma~\ref{lem:lip}.} Write $a_k(x) = W_k z_{k-1}(x) + b_k$ and $z_k = \tanh(a_k)$, and fix a unit vector $v$. We show by induction that $\|D z_k v\|_2 \le \ell_k$ and $\|D^2 z_k[v,v]\|_2 \le h_k$; the case $k = 0$ is immediate. Assume the claim for $k-1$. Then $\|D a_k v\|_2 \le \|\widetilde{W}_k\|_2 \ell_{k-1}$, $\|D a_k v\|_\infty \le \|\widetilde{W}_k\|_{2\to\infty}\ell_{k-1}$, and $\|D^2 a_k[v,v]\|_2 \le \|\widetilde{W}_k\|_2 h_{k-1}$. Since $D^2 z_k[v,v] = \tanh''(a_k) \odot (D a_k v)^{\odot 2} + \tanh'(a_k) \odot D^2 a_k[v,v]$, $|\tanh'| \le 1$, $|\tanh''| \le C_2$, and $\|y^{\odot 2}\|_2 \le \|y\|_\infty \|y\|_2$, we obtain $\|D z_k v\|_2 \le \ell_k$ and $\|D^2 z_k[v,v]\|_2 \le h_k$. Multiplying by $\eta W_{\mathrm{out}}$ and adding the identity gives $\|D_x f_\theta\|_2 \le L_f$ and $\|D_x^2 f_\theta[v,v]\|_2 \le H_f$; the mean-value inequality and the integral form of Taylor's theorem along the segment from $x$ to $x'$ give \eqref{eq:lem_b1}--\eqref{eq:lem_b2}.

\emph{Proposition~\ref{prop:latent}.} For a unit vector $v$, $v^\top \nabla_z^2 h(z) v = \sum_{j=1}^m w_j \tanh''(a_j) (W_{j,:} v)^2$ with $a = Wz + b$. Hence
\begin{equation*}
  \bigl|v^\top \nabla_z^2 h(z) v\bigr| \le C_2 \sum_{j=1}^m |w_j| (W_{j,:} v)^2 = C_2 \|M_h v\|_2^2,
\end{equation*}
which is at most $C_2\|M_h\|_2^2$; the claim follows because $\nabla_z^2 h(z)$ is symmetric. For tightness, let $W = \beta u^\top$ with a unit vector $u$, so that $\|M_h\|_2^2 = \sum_j |w_j|\beta_j^2$, and let $b_j = -\operatorname{sign}(w_j)\,t^\star$ with $t^\star = \operatorname{artanh}(1/\sqrt{3})$. Since $\tanh''(\mp t^\star) = \pm C_2$, at $z = 0$ and $v = u$ every term equals $C_2|w_j|\beta_j^2$, and equality holds.
\end{IEEEproof}

\subsection{Proof of Theorem~\ref{thm:2}}
\begin{IEEEproof}
Drop the index $a$. With $e_h = x_h(\hat{x}_m) - x_h(\hat{x}_0)$ and $\rho_k = e_{k+1} - F_k e_k$, Lemma~\ref{lem:lip} gives $\|\rho_k\|_2 \le \frac{1}{2}H_f\|e_k\|_2^2$. Unrolling $e_{k+1} = F_k e_k + \rho_k$ yields $e_h = \hat{e}_h + \sum_{k=0}^{h-1}\Phi_{h,k+1}\rho_k$. By induction on $h$, using $\|\Phi_{h,k+1}\|_2 \le S_{h,k}$ and $\|e_k\|_2 \le E_k$ for $k < h$, we get $\|e_h - \hat{e}_h\|_2 \le R_h$ and $\|e_h\|_2 \le E_h$, which is Part~(1).
For Part~(2), $\nabla_{xx}^2 c_h \succeq -\mu_h I$ gives $c_h(x_h(\hat{x}_m)) \ge c_h(x_h(\hat{x}_0)) + g_h^\top \hat{e}_h + g_h^\top (e_h - \hat{e}_h) - \frac{1}{2}\mu_h \|e_h\|_2^2$; bounding the third term by $-\|g_h\|_2 R_h$ and the last by $-\frac{1}{2}\mu_h E_h^2$ and summing over $h$ gives \eqref{eq:lb_smooth}, since $\sum_h g_h^\top\hat{e}_h = g^\top\Delta_m$.
For Part~(3)(i), $p_k(x_h(\hat{x}_m)) = p_k(x_h(\hat{x}_0)) + Dp_k\hat{e}_h + \delta_p$ with $\|\delta_p\|_2 \le L_k R_h + \frac{1}{2}H_{p_k}E_h^2$, so the triangle inequality bounds $d_k$ from above, and $\phi_k$ is non-increasing. Part~(3)(ii) follows in the same way from Taylor's theorem for $d_k$; box constraints are handled coordinate-wise. Part~(4): every discarded candidate satisfies $Q_a(\hat{x}_m) \ge \underline{Q}_a^{\mathrm{det}}(\hat{x}_m) \ge U_m$, so a minimizer lies in the evaluated set.
\end{IEEEproof}

\end{document}